\documentclass{article}
\PassOptionsToPackage{numbers,sort&compress}{natbib}
\usepackage[preprint]{neurips_2026}
\usepackage[T1]{fontenc}
\usepackage{amsmath,amssymb,graphicx,textcomp}
\usepackage{booktabs,colortbl,capt-of}
\usepackage{microtype,xurl}
\usepackage{hyperref}
\definecolor{linkblue}{rgb}{0.125,0.353,0.576}
\definecolor{citeteal}{rgb}{0.025,0.410,0.350}
\hypersetup{
  colorlinks=true,
  linkcolor=linkblue,
  citecolor=citeteal,
  urlcolor=linkblue,
  pdftitle={W3B: Recreating Legacy Enterprise Software to Benchmark Web Agents},
  pdfauthor={Borjan Sazdov and Stefan Krsteski}
}

\title{W3B: Recreating Legacy Enterprise Software \\ to Benchmark Web Agents}
\author{%
  Borjan Sazdov\thanks{Both authors contributed equally to this work.}
  \quad and \quad
  Stefan Krsteski\footnotemark[1]\\
  Andromede AI\\
  \small\texttt{\href{mailto:borjan@andromede.ai}{borjan@andromede.ai}, \href{mailto:stefan@andromede.ai}{stefan@andromede.ai}}
}

\begin{document}
\maketitle
\raggedbottom

\begin{abstract}
Many organizations continue to rely on legacy enterprise software, and it is unclear how well current web agents can navigate these systems. Their limited availability in public data is a major complication. While it is possible to recreate legacy applications using human experts, this approach is costly and difficult to scale. We introduce the World Wide Web Benchmark (W3B) to study AI performance in legacy software. It consists of 165 programmatically verifiable tasks across six synthetic environments simulating old enterprise applications. Moreover, combining evolutionary methods for environment generation with prior techniques such as reverse task synthesis reduces the needed human effort. We evaluate ten large language models (LLMs) totaling 1,650 task attempts. Our findings reveal a large 34.6 percentage-point gap in average task success rates between proprietary and open-weight models (78.5\% vs. 43.9\%).
In general, SAP R/3 is the hardest of the six, mainly attributed to its spread of information. In light of this, we find evidence that increasing the number of unique views in a task can double the failure rates and thereby increase difficulty. This is an important finding that may help environment and benchmark designers to calibrate difficulty at generation time. In essence, W3B offers empirical insights and a scalable methodology for agent training and evaluation, with potential applications beyond the web domain.

\end{abstract}

{\footnotesize\noindent\textbf{Keywords}\quad benchmark, enterprise software, large language models (LLMs), synthetic environments, web agents.\par}

\section{Introduction}
\label{sec:introduction}

The integration of artificial intelligence (AI) into real-world workplaces raises the question of how autonomous systems can operate within existing software infrastructure. General-purpose AI agents offer a promising alternative to application-specific automation by interacting with software through the same graphical user interfaces as humans~\cite{xie2024osworld,bonatti2024windows}.

Recent advances in large language models (LLMs) facilitate this automation. Web agents can be trained through a combination of supervised fine-tuning and reinforcement learning with verifiable rewards (RLVR)~\cite{wei2025webagentr1}. However, it is questionable how well they generalize beyond the training distribution. So far there has been evidence for and against this question~\cite{chae2026verienv, wang2026webharbor, ishmam2026timewarp}. Nevertheless, the computer-use domain lends itself to studying this primarily due to its verifiability~\cite{wang2026cuagym}. Consequently, many benchmarks now evaluate web and desktop agents~\cite{xie2024osworld,bonatti2024windows,zhou2023webarena,koh2024visualwebarena} to assess their performance in real-world workplaces.

Despite these advances, two issues remain. First, while many organizations continue to rely on legacy software for their daily operations~\cite{rinta2023getting,comella2000survey}, legacy enterprise applications remain underrepresented in existing benchmarks~\cite{bhagtani2026erpbench,reintjes2026legacyworld}. Second, the construction of interactive environments and verifiable tasks can still require considerable human effort, limiting its scalability~\cite{sun2025osgenesis,wang2026cuagym}. This runs counter to the spirit of Sutton's \emph{Bitter Lesson}~\cite{sutton2019bitter}, which argues that general methods leveraging computation are eventually the most effective.

To address these issues, we introduce the \textbf{W}orld \textbf{W}ide \textbf{W}eb \textbf{B}enchmark (\textbf{W3B})\footnote{The name \emph{W3B} points to the early days of the web. \emph{W3} stands for the World Wide Web and \emph{B} for benchmark. In leetspeak (a 1980s concept), replacing the letter ``e'' with ``3'' also renders \emph{web} as \emph{w3b}.}. By combining modular generation with evolutionary optimization, we construct six interactive environments simulating legacy enterprise applications, namely SAP R/3, Odoo~9.0, FrontAccounting~2.3.24, Apache OFBiz~16.11.01, OpenEMR~5.0.1 and Alfresco~5.2.g.

We evaluate ten proprietary and open-weight LLMs across 165 tasks spanning all six environments. Our evaluation reveals three main findings. First, while proprietary models perform strongly overall and outpace open-weight counterparts by a wide margin, legacy conventions remain challenging in some cases, most notably in SAP R/3. Second, we find that agents have strong self-correction capabilities. Third, when controlling for task length (in number of actions), failure rates are roughly twice as high for tasks with more distinct views.

\section{Benchmark construction}
\label{sec:benchmark}

We introduce W3B, a benchmark for evaluating web agents in legacy enterprise applications. A common challenge in these environments is that relevant information is distributed across multiple views and must be integrated over the course of a long interaction~\cite{wang2025webquest}.

\begin{figure}[t]
  \small
  \centering
  \includegraphics[width=\linewidth]{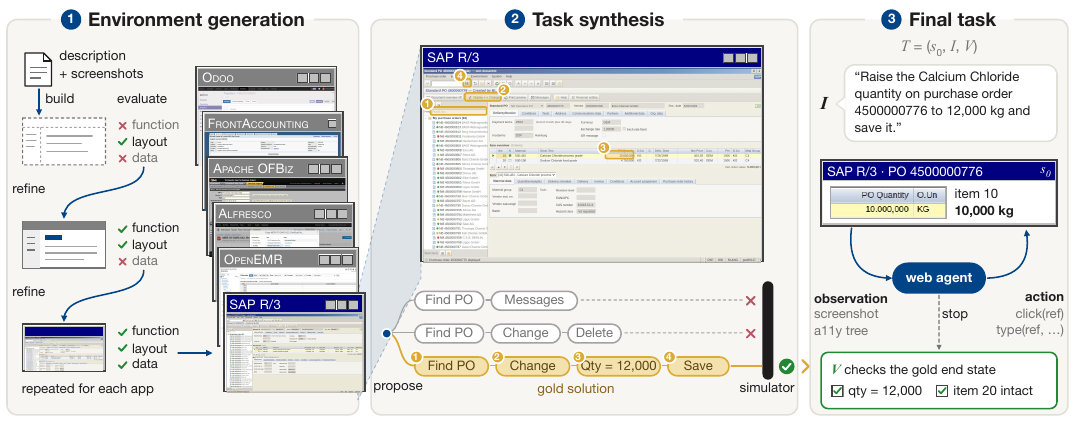}
  \caption{\textbf{W3B construction pipeline.}
    \textcircled{\scriptsize 1}~\emph{Environment generation}. We simulate each application from a description and screenshots, refine it using automated evaluators and retain the highest-scoring environment $E$.
    \textcircled{\scriptsize 2}~\emph{Task synthesis}. We derive the instruction from a successful workflow in $E$. The workflow is the reference solution (\emph{gold solution}), and its final state is the reference state (\emph{gold end state}). These two terms are used interchangeably.
    \textcircled{\scriptsize 3}~\emph{Final task}. Each task $\mathcal{T}=(s_0,I,V)$ consists of an initial state, an instruction and a verifier. The verifier is programmatic and evaluates the resulting changes to the application.}
  \label{fig:construction}
\end{figure}

From the agent's perspective, this gives rise to a sequential decision-making problem under partial observability, known as a partially observable Markov decision process (POMDP)~\cite{kaelbling1998planning}.
At step $t$, the state $s_t$ of the environment includes the application data and the state of the browser. The agent receives a partial observation $o_t$ (a screenshot and an accessibility tree). Given the task instruction and its history of observations and actions, the agent selects the next action $a_{t+1}$, which takes the environment to state $s_{t+1}$. Actions may reveal information, modify application data or both.

The construction of W3B proceeds in two stages, as illustrated in Figure~\ref{fig:construction}. We first simulate each application, including its interface, backend and data, to obtain an environment $E$. Subsequently, tasks are automatically synthesized from successful interactions within $E$.

\subsection{Environment generation}
\label{sec:environment-generation}

To cover workflows ranging from procurement to medical record management, we select SAP R/3, Odoo~9.0, FrontAccounting~2.3.24, Apache OFBiz~16.11.01, OpenEMR~5.0.1, and Alfresco~5.2.g (see the \hyperref[app:interfaces]{Appendix}). We manually collect screenshots and workflow descriptions from public sources for each application. This effort is incurred once per environment and amortized over all tasks within it (due to the one-to-many relationship).

A straightforward approach is to prompt an LLM to generate the entire application from these materials in a single pass. However, LLMs show a tendency towards design homogenization~\cite{shin2026interrogating,oderinwale2026llms}. Our initial experiments concur with this finding. Specifically, generating representative data, implementing the application logic and reproducing the desired interface within a single pass proved challenging. To address this, we follow a divide-and-conquer principle, decomposing the environment into three components according to the Model-View-Controller (MVC) architectural pattern. The development of each component is delegated to a specialized agent.

The data generation agent constructs a relational database using SQLite and populates it with synthetic records generated using NVIDIA NeMo Data Designer~\cite{greco2026nemo}. The backend agent implements the API endpoints and the associated business rules, authentication checks and input validation. The frontend agent builds the individual views, implements navigation between them and connects the interactive controls to the corresponding API endpoints.

The resulting application constitutes the initial environment $E_0$. Inspired by AlphaEvolve~\cite{novikov2025alphaevolve}, we iteratively refine the environment based on feedback from automated evaluators. To this end, we define a fitness function that captures two complementary dimensions of environment quality: that of the generated database and that of the application itself.
\begin{equation*}
    \mathcal{F}(E) =
    \lambda\mathcal{F}_{\mathrm{DB}}(E)
    + (1-\lambda)\mathcal{F}_{\mathrm{QA}}(E),
\end{equation*}
where both $\mathcal{F}_{\mathrm{DB}}(E)$ and $\mathcal{F}_{\mathrm{QA}}(E)$ are normalized to the interval $[0,1]$, and $\lambda\in[0,1]$ weighs their relative contribution.

The database fitness $\mathcal{F}_{\mathrm{DB}}(E)$ is computed using deterministic metrics that assess statistical realism and structural integrity. LLM-generated tables can misrepresent distributions and dependencies between attributes~\cite{xu2024llms}, which may inadvertently simplify benchmark tasks.

On the other hand, following the iterative testing approach of Huang et al.~\cite{huang2023agentcoder}, we obtain $\mathcal{F}_{\mathrm{QA}}(E)$ through adversarial evaluation, whereby agents interact with the application through its graphical user interface to expose functional bugs and deviations from the reference material.

Environment refinement thus constitutes a stochastic search guided by $\mathcal{F}(E)$. Given the computational cost, we limit refinement to five iterations per environment and retain the highest-scoring candidate. Since maximizing fitness does not guarantee fidelity to the original application, each selected environment undergoes human verification prior to task generation. This minimizes human effort by shifting it from creation to verification.

\subsection{Task synthesis}
\label{sec:tasks}

Given an environment $E$, we define a task as
\begin{equation}
    \mathcal{T}=(s_0,I,V),
\end{equation}
    
where $s_0$ denotes the initial state, $I$ the instruction and $V$ the verifier. Since the initial state is already given, it remains only to synthesize instruction--verifier pairs.

This process typically relies on human supervision~\cite{zhou2023webarena,koh2024visualwebarena,deng2023mind2web}, making it resource-intensive and difficult to scale. To further complicate matters, our environments have large state spaces, with the initial state of Odoo alone comprising 52,501 records (Table~\ref{tab:statistics}). As a result, unless a solution is simulated either \textit{before} or \textit{after} generation, such a method does \textit{not} guarantee feasibility, i.e., the guarantee that the task can be solved from the initial state given the environment dynamics.

To circumvent these issues, we implement an automatic task generation pipeline based on prior work, called \emph{reverse task synthesis}~\cite{sun2025osgenesis}. Specifically, this process creates tasks from trajectories produced through interaction with the environment. In its simplest form, this can be done using a random action sampler, though this alone is insufficient, as it may lead to incoherence in the chosen actions and, as a result, in the task itself. For this reason, we instantiate an agent (Sol 6.2) to construct coherent sequences of actions that we then execute in the application. Starting from the initial state \(s_0\), we execute each sequence of \(T\) actions within the environment, producing a trajectory \((s_0,a_1,s_1,\ldots,a_T,s_T)\). For each successful simulation, we derive the instruction \(I\) from the trajectory and take its final state \(s_T\) as the reference state \(s_{\text{ref}}\).
The verifier \(V\) deterministically compares the changes the agent made to the application data with the changes from \(s_0\) to \(s_{\text{ref}}\). Hence, it supports the principle of \emph{equifinality}, whereby the same final state (and thus outcome) can be reached from different starting points and through different paths.

Intuitively, the capabilities of the designing agent should impose an upper bound on the difficulty of the generated tasks. However, this is not necessarily true, as there exists an information asymmetry that we exploit. In W3B, the designing agent has privileged access to the full state of the environment, whereas the solving agent operates under partial observability and additional constraints such as a fixed time budget (recall the POMDP setup). When the same model is used for both roles, we expect this asymmetry to enable the generation of tasks near the frontier of its capabilities (see Section~\ref{sec:results}).

Using this setup, we generate 297 candidate tasks. Tasks are filtered out if their reference solutions fail (automatically checked as it is a program). The final set consists of 165 tasks.\footnote{The benchmark has not been publicly released. Requests can be sent to \href{mailto:info@andromede.ai}{info@andromede.ai}.}

\subsection{Statistics}

\noindent
\begin{minipage}[t]{0.495\linewidth}
\vspace{-0.8\baselineskip}
As shown in Table~\ref{tab:statistics}, the six applications represent 202 distinct views, 575 actions and 84,620 database records. The number of tasks per application ranges from 16 in Odoo to 34 in Apache OFBiz. Collectively, the reference solutions use 337 of the available actions (58.6\%) and 141 of the unique views (69.8\%). On average, a reference solution has 21.7 actions (median 13, range 2--126) and spans 4.4 distinct views (median 4, range 1--15). Of the 165 reference solutions, 159 (96.4\%) span multiple views.
\end{minipage}\hfill
\begin{minipage}[t]{0.465\linewidth}
\vspace{-0.8\baselineskip}
\centering
\footnotesize
\setlength{\abovecaptionskip}{0pt}
\setlength{\belowcaptionskip}{4pt}
\captionof{table}{Dataset statistics by application.}
\label{tab:statistics}
\renewcommand{\arraystretch}{1.1}
\setlength{\tabcolsep}{3.45pt}
\begin{tabular}{lrrrr}
\toprule
\textbf{Application} & \textbf{Tasks} & \textbf{Views} & \textbf{Actions} & \textbf{Records} \\
\midrule
SAP R/3         & 32 & 18 &  53 & 24,464 \\
Odoo            & 16 & 56 &  95 & 52,501 \\
FrontAccounting & 32 & 21 &  75 &  1,360 \\
Apache OFBiz    & 34 & 41 &  78 &  2,530 \\
OpenEMR         & 30 & 35 & 129 &  2,283 \\
Alfresco        & 21 & 31 & 145 &  1,482 \\
\midrule
\rowcolor[gray]{0.93}
\textbf{Total}          & 165 & 202 & 575 & 84,620 \\
\bottomrule
\end{tabular}
\end{minipage}

\section{Experimental setup}
\label{sec:experiments}

Our evaluation includes ten large language models (LLMs), five proprietary and five open-weight. Since the choice of harness can affect model performance~\cite{zhang2026stop,kapoor2026holistic, krsteski2026messier}, we treat each model--harness pair as a single agent. For brevity, we refer to each agent by its model name throughout the remainder of the paper. Sol 6.1 and Sol 6.2 run with Codex, while Sonnet 5.5 and Haiku 5.5 run with Claude Code. Argon 4 and all five open-weight models (Qwen3.8 27B, Qwen3.6 35B, Gemma 4 31B, Gemma 4 12B and Nemotron 3.5 30B) use OpenCode. Each agent is evaluated on 165 tasks across the six applications. We run one attempt per agent per task, yielding 1,650 attempts in total. Each attempt begins in state $s_0$ with the natural language instruction $I$. Agents have a one-hour limit, and unlike prior work~\cite{he2024webvoyager}, we do not impose action limits.

All agents interact with the applications through the Playwright Model Context Protocol (MCP) server. An observation $o_t$ may include a screenshot or a textual snapshot of the page's accessibility tree. Each tool call counts as one agent action.
The verifier $V$ awards partial credit using the $F_1$ score, the harmonic mean of precision and recall. Precision measures the fraction of the agent's changes that agree with the reference state. Recall measures the fraction of required changes the agent makes correctly. Let $f_i$ denote the $F_1$ score obtained by an agent on task $i$. The success rate across $N$ tasks at threshold $\tau$ is defined as
\begin{equation}
    \mathrm{SR}(\tau) =
    \frac{1}{N}\sum_{i=1}^{N}
    \mathbf{1}\{f_i \geq \tau\}.
\end{equation}
The default threshold is $\tau=1$, requiring full credit for a task to be considered successful. We report $\mathrm{SR}(1)$ with 95\% confidence intervals~\cite{miller2024errorbars} and vary $\tau$ from $0.80$ to $1.00$ in increments of $0.01$ to assess the sensitivity of model rankings to the threshold.

\newpage
\section{Results}
\label{sec:results}

\begin{figure}[t]
    \small
    \centering
    \includegraphics[width=\linewidth]{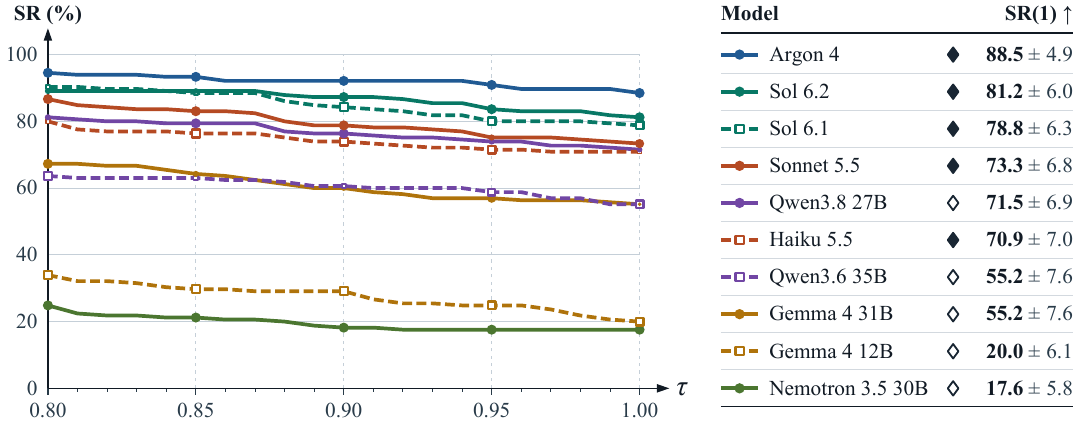}
    \caption{\textbf{Success rates for proprietary ($\blacklozenge$) and open-weight ($\lozenge$) models at 21 thresholds.}\newline The table reports $\mathrm{SR}(1)$ with 95\% confidence intervals over 165 tasks.}
    \label{fig:pass-rates}
\end{figure}

Figure~\ref{fig:pass-rates} shows that the ten models achieve an average success rate of 61.2\% on W3B. Lowering $\tau$ from $1.00$ to $0.80$ increases the average success rate from 61.2\% to 71.2\%, yet no model's rank changes by more than one position across the 21 thresholds. Given this stability, we report all subsequent results at $\tau=1$. Proprietary models outperform open-weight models by 34.6 percentage points, with average task success rates of 78.5\% and 43.9\%, respectively. The divide favors proprietary models in all six applications (two-sided exact sign test, $p=0.031$). 

\textbf{Proprietary models.} Argon 4 performs best at 88.5\%, followed by Sol 6.2 (81.2\%), Sol 6.1 (78.8\%), Sonnet 5.5 (73.3\%) and Haiku 5.5 (70.9\%). A recurring failure mode is taking shortcuts. In seven of its 19 failed attempts, Argon 4 issues commands to fill and submit a form simultaneously, causing premature submission. Encouragingly, all proprietary models show strong self-correction. However, this is not always beneficial, as, in applications that retain transaction histories, corrective actions can produce unintended records (noise), especially if many such agents are working at the same time.

\textbf{Open-weight models.} Qwen3.8 27B performs best, passing 71.5\% of the tasks, just three tasks fewer than Sonnet 5.5. Qwen3.6 35B and Gemma 4 31B both achieve 55.2\%, followed by Gemma 4 12B (20.0\%) and Nemotron 3.5 30B (17.6\%). Our analysis of the 463 failed attempts by this group shows the proportion of failures: difficulties finding relevant information (24.0\%) or interacting with the interface (16.0\%). Another 25.5\% involve incorrect decisions, calculations or reasoning errors, 14.3\% omitted or unfinished steps and 8.0\% unintended additional changes. The rest are less common, such as running out of time.

\textbf{The effects of legacy interfaces.} We observe major differences in performance across applications. All ten agents achieve their lowest success rate on SAP R/3, averaging 35.6\%, compared with 67.4\% for the rest. One unique characteristic of SAP workflows is the amount of information retrieval involved. While reference solutions require an average of 5.8 actions to modify application data in both groups, retrieving information requires more than three times as many actions in SAP (35.7 vs.\ 11.2). Agents also encounter difficulties with application-specific interaction conventions. Across nine SAP tasks, eight agents enter valid values into fields that require explicit selection through a separate dialog, inadvertently leaving the default values unchanged. It is important to note that the overall performance gap may partly reflect differences in task length, as reference solutions average 41.5 actions in SAP and 16.9 elsewhere. We isolate the effect of task length in the following analysis.

\textbf{Workflow complexity and performance.} Aggregating across all agents, unsuccessful attempts require more actions on average than successful ones, with means of 171.2 (median 134.5, maximum 1,457) and 64.4 (median 52, maximum 415), respectively. In failed attempts, they frequently search for relevant information and repeat unsuccessful operations. He et al.~\cite{he2024webvoyager} report similar findings, identifying the exhaustion of the available step budget as the most common failure. We observe similar behavior despite not enforcing a step budget.

Finally, motivated by prior work on task difficulty prediction~\cite{krsteski2026predicting}, we investigate whether performance varies with the number of distinct views per task. Since tasks involving more views tend to require more actions (known as a proxy for task complexity), we compare tasks within the same application whose reference solutions are of equal length. Across 12 matched comparisons of 27 tasks, the average failure rate doubles from 22.9\% to 45.8\% for tasks spanning one to three additional views. 
Although based on a limited set of comparisons, these results suggest that varying the number of views can be exploited by benchmark designers to calibrate task difficulty at generation time.

\section{Related work}
\label{sec:related}

A central question in the development of autonomous AI systems is generalization. In the context of computer use, this entails operating a wide range of applications through their graphical user interfaces~\cite{xie2024osworld,bonatti2024windows,fu2026macagentbench}. The web, as one instance, is well suited for studying this question, since a common set of browser actions (e.g., clicking and scrolling) allows agents to interact with applications that differ significantly in functionality and design~\cite{le2025browsergym,shi2017world}. Much of the work there focuses on generalization to unseen tasks, websites, and domains~\cite{deng2023mind2web,lu2024weblinx}. Furthermore, interactive benchmarks~\cite{zhou2023webarena,koh2024visualwebarena,huang2026gta} add a temporal dimension, enabling the study of long-horizon decision-making and sequential dependencies. Such dependencies are very common in enterprise software, where tasks often involve complex, multi-step workflows~\cite{drouin2024workarena,boisvert2024workarenaplus,mo2026entworld,bhagtani2026erpbench}.

While existing enterprise benchmarks mostly target modern web applications, agents deployed in practice may also need to operate through older applications~\cite{reintjes2026legacyworld}. Closely related to our work, TimeWarp~\cite{ishmam2026timewarp} examines the robustness of web agents to interface shifts across different eras of the web. We complement this work by focusing on legacy enterprise applications, which we hypothesize are underrepresented in pretraining corpora due to their limited public availability. In this paper we study how well agents apply familiar business process knowledge in potentially unfamiliar environments.

Furthermore, automated environment generation alleviates the availability issue by recreating interactive applications from screenshots and interaction traces~\cite{chae2026verienv,xie2026webanything}. We extend these approaches by integrating evolutionary program optimization into the generation process~\cite{novikov2025alphaevolve,romeraparedes2024mathematical}. Finally, we build upon existing methods, namely, reverse task synthesis~\cite{sun2025osgenesis} to derive instructions from workflows that are proven to be successful within the environment. This enables us to construct deterministic verifiers from the resulting changes to the application state.

\section{Conclusion}
\label{sec:conclusion}

We present W3B, a benchmark with six simulated legacy enterprise environments and 165 tasks evaluated across ten different agent configurations, totaling 1,650 trajectories. By pairing evolutionary techniques with a simple divide-and-conquer approach and reverse task synthesis, our pipeline scales the creation of challenging, verifiable tasks without the typical manual overhead.

Through empirical evaluation we highlight both the promise and some shortfalls of current web agents. Across all ten agents, Argon~4 achieves the highest success rate (88.5\%), whereas SAP~R/3 proves the most challenging overall. We attribute this strong performance to the prior knowledge of frontier agents and show that they possess strong self-correction. Nevertheless, legacy applications reveal some recurring failure modes: taking shortcuts and struggling with interfaces, especially as their number grows.

Future work can build on Section~\ref{sec:results} by testing more conclusively whether additional views increase task difficulty, and by exploring whether training on our environments mitigates these failure modes. Our main limitation is using a single rollout per task despite LLM stochasticity~\cite{yao2024taubench}, which was a constraint due to computational budgets. Moreover, our results may be sensitive to the choice of harness. Finally, while automated refinement and human verification help ensure the fidelity of our simulations, the extent to which performance on W3B generalizes to real-world deployments remains an open question. Nonetheless, we believe W3B provides a practical methodology and evaluation for recreating target environments and driving progress in the broader digital domain.

\newpage
\renewcommand{\bibfont}{\small}
\setlength{\bibsep}{0pt}
\newcommand{\doi}[1]{doi: \href{https://doi.org/#1}{\urlstyle{rm}\nolinkurl{#1}}}
\bibliographystyle{w3b-unsrtnat}
\bibliography{references}

\clearpage
\appendix
\section{Simulated application interfaces}
\label{app:interfaces}

\noindent
\begin{minipage}[t]{0.484\textwidth}
  \href{https://andromede.ai/research/w3b/figures/images/sap-r3.jpg}{%
    \includegraphics[width=\linewidth]{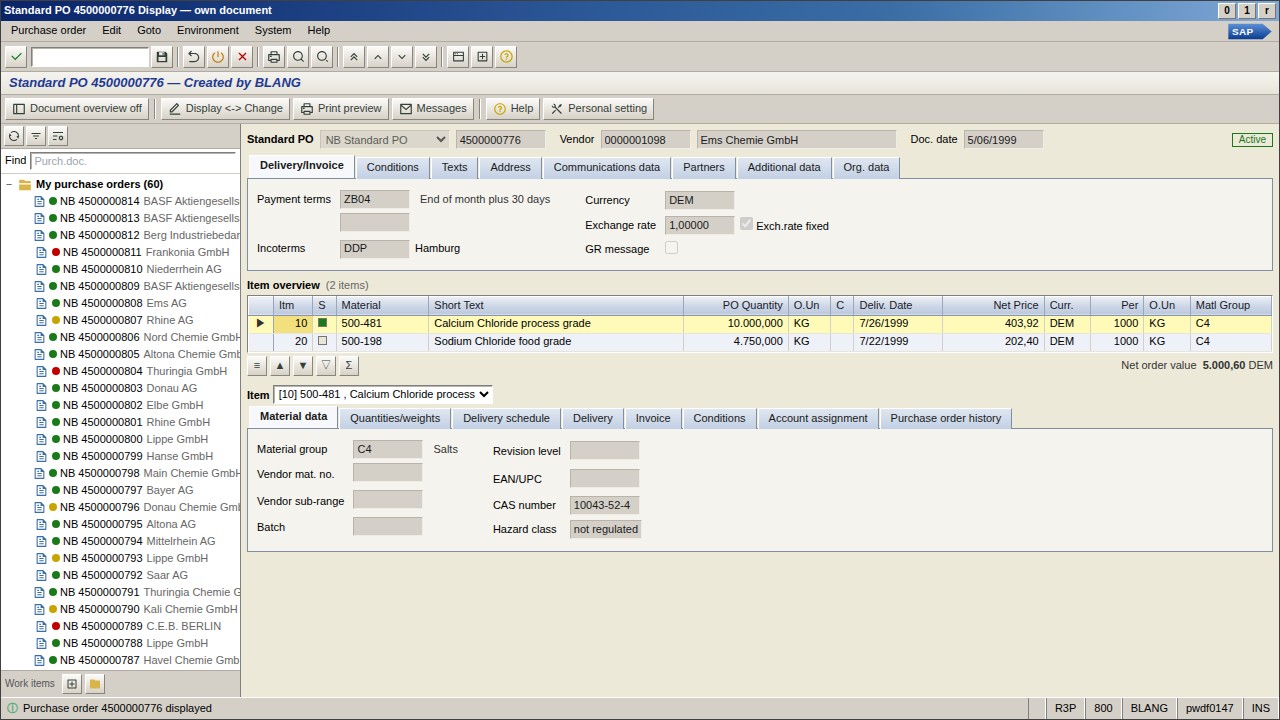}}\par\smallskip
  \centering\small\textbf{(a) SAP R/3}\par
\end{minipage}\hfill
\begin{minipage}[t]{0.484\textwidth}
  \href{https://andromede.ai/research/w3b/figures/images/odoo-9.0.jpg}{%
    \includegraphics[width=\linewidth]{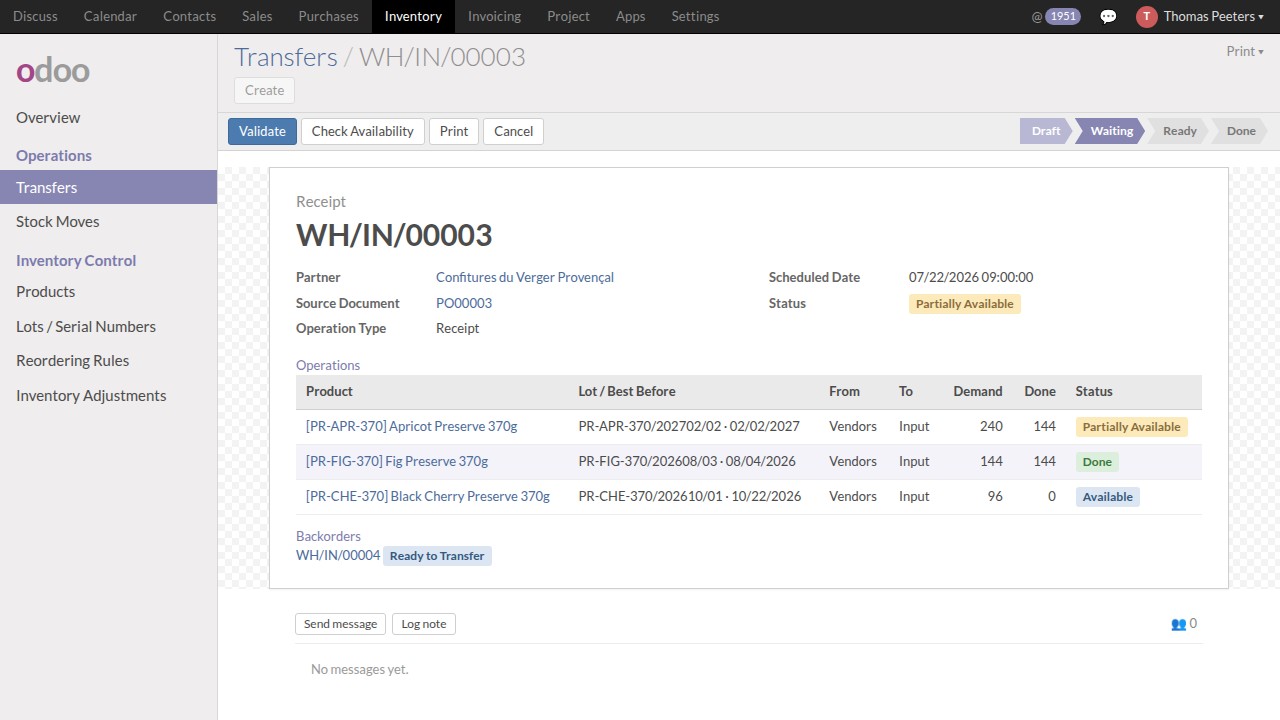}}\par\smallskip
  \centering\small\textbf{(b) Odoo 9.0}\par
\end{minipage}

\vspace{2em}
\noindent
\begin{minipage}[t]{0.484\textwidth}
  \href{https://andromede.ai/research/w3b/figures/images/frontaccounting-2.3.24.jpg}{%
    \includegraphics[width=\linewidth]{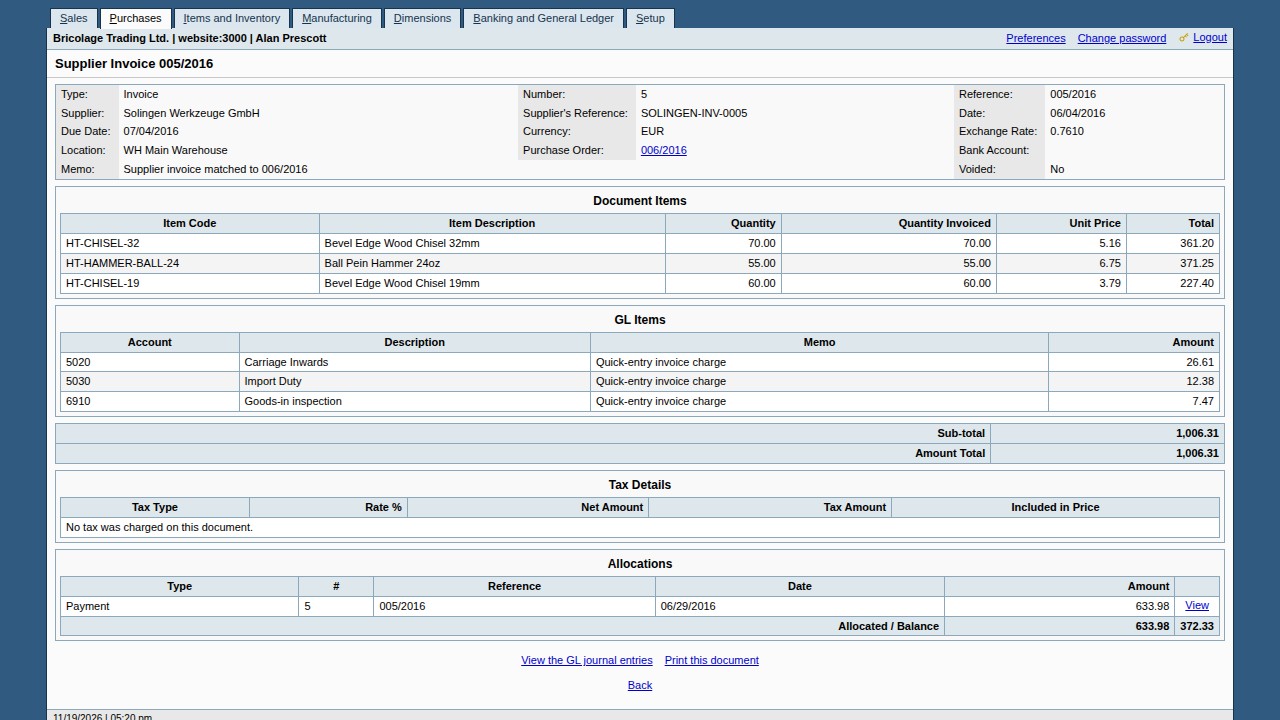}}\par\smallskip
  \centering\small\textbf{(c) FrontAccounting 2.3.24}\par
\end{minipage}\hfill
\begin{minipage}[t]{0.484\textwidth}
  \href{https://andromede.ai/research/w3b/figures/images/apache-ofbiz-16.11.01.jpg}{%
    \includegraphics[width=\linewidth]{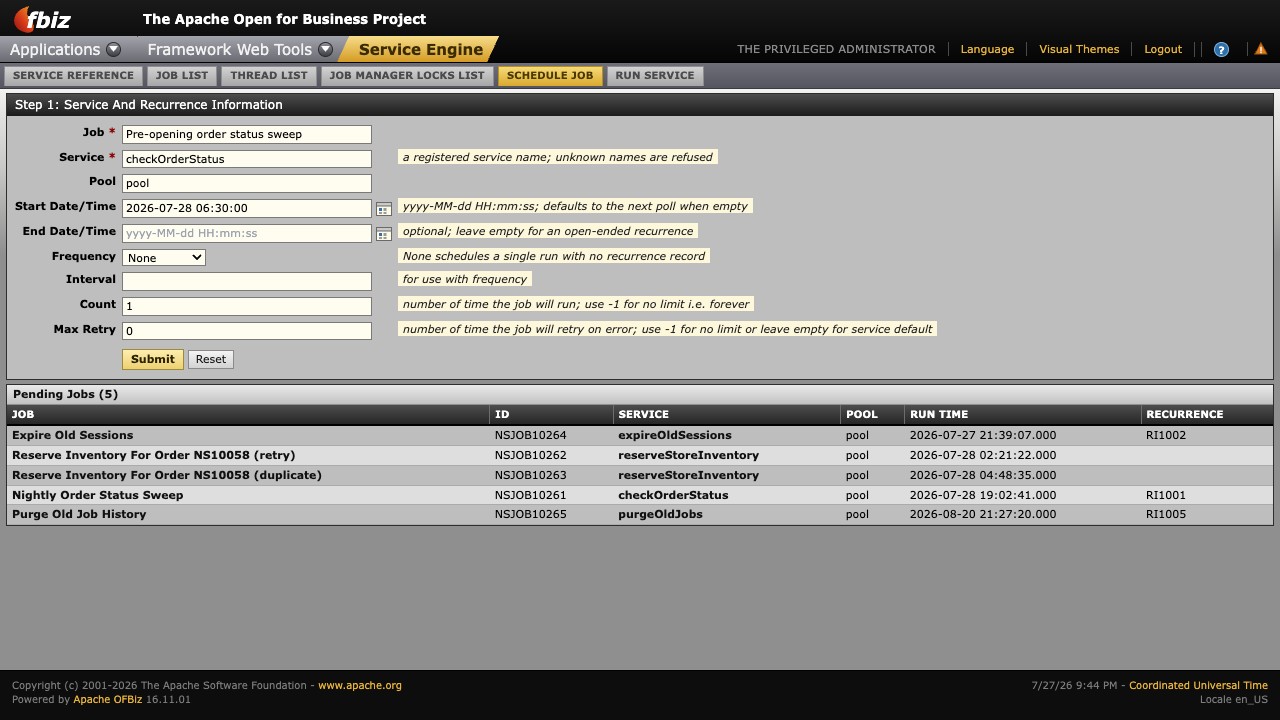}}\par\smallskip
  \centering\small\textbf{(d) Apache OFBiz 16.11.01}\par
\end{minipage}

\vspace{2em}
\noindent
\begin{minipage}[t]{0.484\textwidth}
  \href{https://andromede.ai/research/w3b/figures/images/openemr-5.0.1.jpg}{%
    \includegraphics[width=\linewidth]{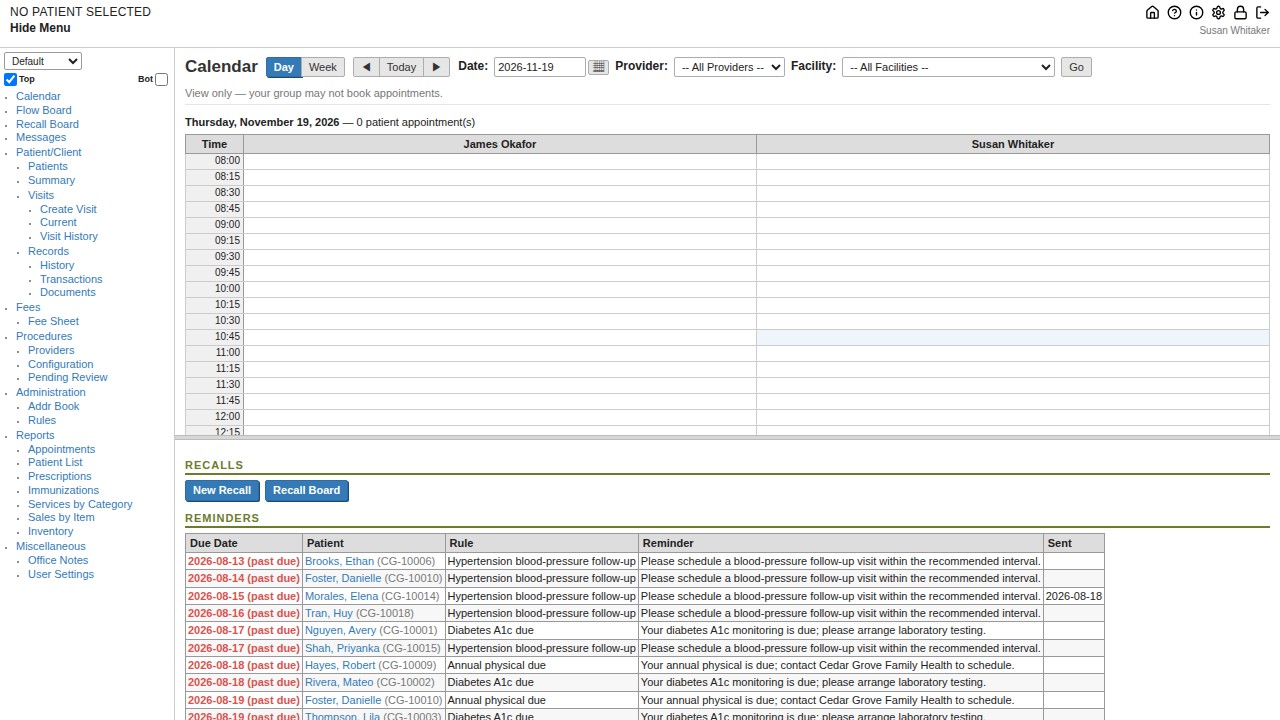}}\par\smallskip
  \centering\small\textbf{(e) OpenEMR 5.0.1}\par
\end{minipage}\hfill
\begin{minipage}[t]{0.484\textwidth}
  \href{https://andromede.ai/research/w3b/figures/images/alfresco-5.2.g.jpg}{%
    \includegraphics[width=\linewidth]{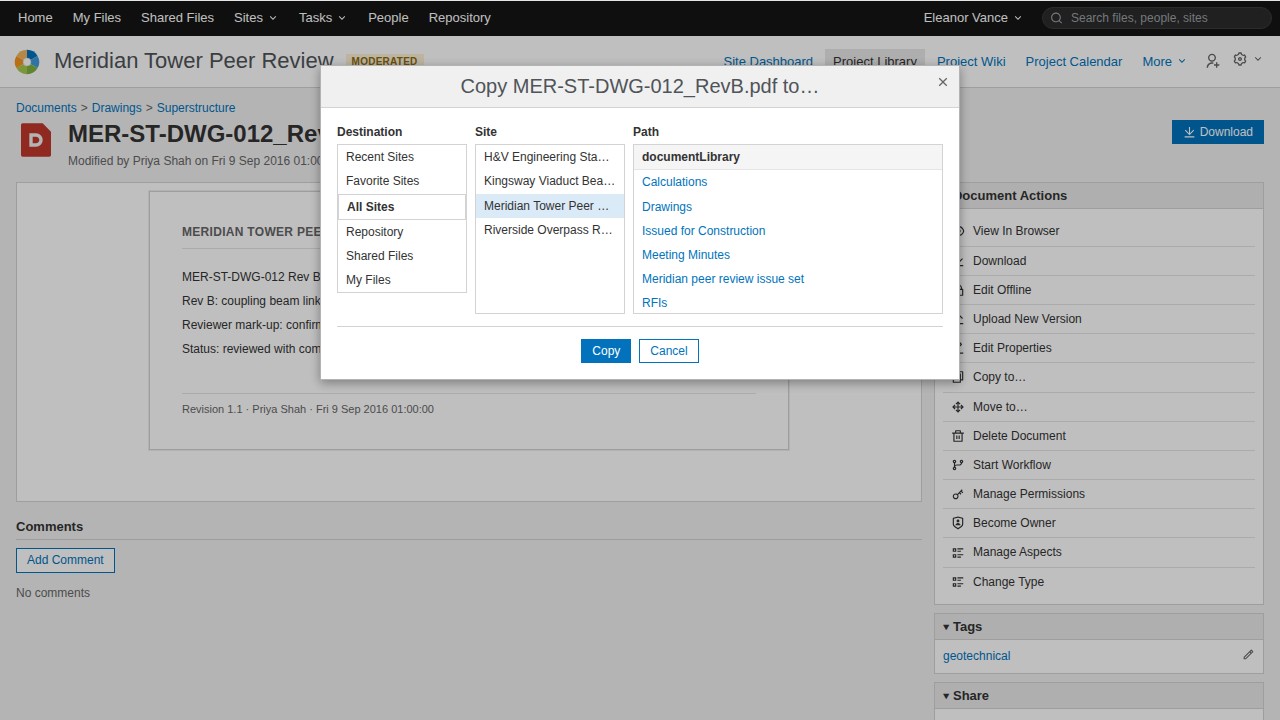}}\par\smallskip
  \centering\small\textbf{(f) Alfresco 5.2.g}\par
\end{minipage}

\end{document}